\documentclass[11pt,letterpaper]{article}
\usepackage[letterpaper, margin=1in]{geometry} 
\usepackage{amssymb}%
\usepackage{natbib}%
\setcitestyle{numbers}%
\usepackage{amsmath}%
\usepackage{amsfonts}%
\usepackage{amssymb}%
\usepackage{booktabs}%
\usepackage{siunitx}%
\usepackage{chemfig}%
\usepackage[version=3]{mhchem}%
\usepackage{lineno}%
\usepackage{times}%
\setcitestyle{square}%
\usepackage{float}%
\usepackage{multirow}%
\usepackage{multicol}%
\usepackage{algorithm}%
\usepackage{algorithmic}%
\usepackage{graphicx}%
\usepackage{caption}%
\usepackage{subcaption}%
\usepackage[T1]{fontenc}%
\usepackage{balance}%
\usepackage{tabularx}%
\usepackage{tabularray}%
\usepackage{makecell}%
\let\cline\cmidrule%
\renewcommand{\cline}[1]{\cmidrule{#1}}
\usepackage{pgfplots,pgfplotstable}%
\pgfplotsset{compat=1.17}%
\definecolor{mygreen}{HTML}{009900}%
\definecolor{myred}{HTML}{CC0000}%
\definecolor{myblue}{HTML}{0000CC}%
\definecolor{mysky}{HTML}{0075FB}%
\definecolor{myyellow}{HTML}{F4D03F}%
\definecolor{myyellow1}{HTML}{FFA500}%
\definecolor{myblack}{HTML}{212F3D}%
\definecolor{myorange}{HTML}{ff4500}%
\definecolor{mybrown}{HTML}{B22222}%
\definecolor{myblack}{HTML}{000000}%
\usepackage{stfloats}%
\usepackage{listings}%
\usepackage{mathrsfs}%
\usepackage[title]{appendix}%
\usepackage{xcolor}%
\usepackage{textcomp}%
\usepackage{manyfoot}%
\usepackage{booktabs}%
\usepackage{nicematrix}
\usepackage{siunitx}
\usepackage{lmodern}
\usepackage{tabularx}

\usepackage[utf8]{inputenc} 
\usepackage[T1]{fontenc}    
\usepackage{amsmath, amssymb, amsfonts}       
\usepackage{graphicx}       
\usepackage{microtype}      
\usepackage{hyperref}       
\usepackage{abstract}       
\usepackage{graphicx}
\usepackage{float}
\usepackage{caption}
\usepackage{enumitem}
\usepackage{subcaption}
\usepackage{amsmath}
\usepackage{amssymb}
\usepackage{adjustbox}
\usepackage{tabularx}
\usepackage{array}
\usepackage{balance}
\usepackage{makecell}
\usepackage{xcolor}
\usepackage{algorithm} 
\usepackage{pgfplots}
\pgfplotsset{compat=newest}
\usepackage{array}
\usepackage{algorithmic}
\usepackage{soul}
\usepackage{pifont}
\usepackage{multirow}

\newcommand\blfootnote[1]{%
  \begingroup
  \renewcommand\thefootnote{}\footnote{#1}%
  \addtocounter{footnote}{-1}%
  \endgroup
}
\definecolor{mygreen}{HTML}{009900}%
\definecolor{myred}{HTML}{CC0000}%
\definecolor{myblue}{HTML}{0000CC}%
\definecolor{mysky}{HTML}{0075FB}%
\definecolor{myyellow}{HTML}{F4D03F}%
\definecolor{myyellow1}{HTML}{FFA500}%
\definecolor{myblack}{HTML}{212F3D}%
\definecolor{myorange}{HTML}{ff4500}%
\definecolor{mybrown}{HTML}{B22222}%
\definecolor{myblack}{HTML}{000000}
\definecolor{mygreen1}{HTML}{056608}%
\definecolor{mypink}{HTML}{FF1493}
\definecolor{mypurple}{HTML}{663399}%

\hypersetup{
    colorlinks=true,
    linkcolor=blue,
    filecolor=magenta,      
    urlcolor=cyan,
    citecolor=blue,
}

\title{\textbf{Information-Preserving Subgraph Learning with Mamba for Scalable Traffic Speed Prediction}}
\author{Pritam Bikram$^1$, Shubhajyoti Das$^1$, Arindam Biswas$^1$, \\ and Bhargab B. Bhattacharya$^1$\\ \\
        $^1$ Indian Institute of Engineering Science and Technology, Shibpur\\
         \\
        Email(s): pritambikram6@gmail.com, dasshubhajyoti@gmail.com,
        barindam@gmail.com,\\
        bhargab@isical.ac.in
        }

\date{24$^{th}$ December 2026}

\begin{document}

\maketitle
\begin{abstract}
Accurate traffic speed prediction is a fundamental requirement for Intelligent Transportation Systems (ITS) to mitigate congestion, economic losses, and environmental impact. Graph-based models have demonstrated strong predictive capability; however, they often operate on full-scale traffic graphs, leading to redundant information propagation and substantial computational overhead. Moreover, increased model complexity in recent approaches does not necessarily translate to improved scalability or robustness. Existing spatial–temporal frameworks predominantly rely on recurrent architectures such as GRU and LSTM or attention-based transformers to model temporal dependencies. However, integrating lightweight state-space models such as Mamba into graph-based spatial–temporal learning remains challenging. In addition, traffic networks often contain nodes exhibiting highly similar temporal patterns, resulting in redundant spatial information that increases model complexity and introduces ambiguity in prediction. This paper proposes an information-preserving subgraph learning framework with Mamba-based temporal modeling for scalable traffic speed prediction. We construct correlation-driven subgraphs to compress the original traffic graph while retaining essential spatial characteristics, thereby mitigating duplicate information propagation. GraphSAGE is employed to extract localized spatial representations from the compact substructures. To efficiently capture long-range temporal dependencies, a bidirectional Mamba architecture is incorporated within the spatial–temporal framework. External contextual factors, including weekday and holiday indicators, are integrated through attention-based fusion. Experiments on four benchmark traffic speed datasets demonstrate that the proposed approach improves prediction accuracy while reducing computational complexity, highlighting its effectiveness for large-scale Intelligent Transportation Systems.
\end{abstract}
\blfootnote{The work done by B. B. Bhattacharya was supported by the ANRF Prime Minister Professorship Grant at IIEST, Shibpur.}
\section{Introduction}
\label{Intro}
Traffic congestion has become a major issue due to the rapid growth of urbanization and the number of vehicles~\cite{zheng2023integrating}. ITS plays a leading role in developing smart cities by maintaining smooth and safe traffic movement~\cite{shaygan2022traffic}. Traffic speed forecasting is a principal component of ITS to alleviate traffic congestion, reduce travel time and steer daily commuters efficiently~\cite{kuo2023public}. Moreover, it aids in establishing sustainable cities by addressing the economic and environmental losses~\cite{lv2014traffic,zheng2014urban}. Many advanced deep learning models and spatial-temporal frameworks are leveraged to forecast the traffic speed using spatial-temporal information~\cite{zhang2023adaptive, jeong2021comprehensive, ren2020global}. However, it is a critical concern to design a lightweight and efficient framework that encapsulates spatial-temporal information for traffic speed prediction. 

Over the last decades, traffic forecasting has drawn the attention of a significant number of researchers. As a result, many deep learning models and their advanced variants are utilized to predict the traffic speed, capturing spatial-temporal details. Initially, the statistical models were employed to predict the traffic speed~\cite{comert2013online,qin2011rise}. However, they are unable to capture the non-linear traffic patterns. Later, the sequential models and their variants were used to capture temporal patterns for traffic speed forecasting~\cite{sutskever2014sequence,cho2014properties,rajalakshmi2025day}. Nevertheless, the sequential models suffer from long-term dependencies and difficulties in capturing spatial information. Therefore, hybrid models consisting of CNNs and sequential models were engaged in processing the traffic information~\cite{ma2022novel, yang2023short}. However, CNNs have limitations in capturing spatial information from the traffic graph. The attention mechanism is incorporated into sequential models, such as GRU and LSTM, to capture spatial-temporal information~\cite{chauhan2024novel,abdelraouf2021utilizing}. Moreover, the self-attention embedded transformer models were also included to predict the traffic speed~\cite{ramana2023vision}. Nonetheless, the attention-based models struggle to capture the spatial information from the traffic graph. GNNs have provided a breakthrough in transportation research by capturing the spatial information from non-grid traffic data. Later, GNNs and sequential models augmented frameworks were generally employed to forecast the traffic speed using spatial-temporal information~\cite{zhao2019t,guo2019attention,zhang2025traffic,huang2024multi}. 

\begin{figure}[!ht]
    \centering
    \includegraphics[width=\textwidth]{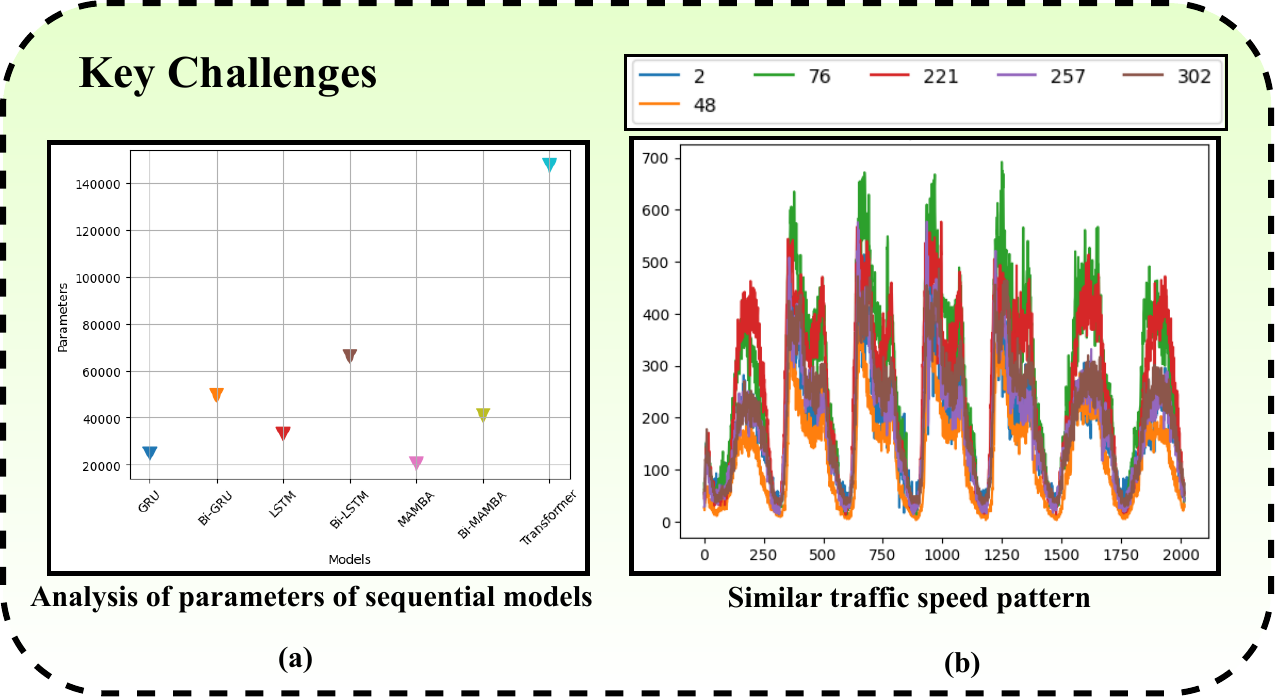}
    \caption{Key challenges. Figure \ref{fig: Key challenges}(a) illustrates the parameters of the sequential models and linear state space model, Mamba. Figure \ref{fig: Key challenges}(b) depicts the traffic speed of different nodes where $2$,$76$, $221$, $257$, $302$, and $48$ are the graph nodes.  }
    \label{fig: Key challenges}
\end{figure}

Despite the advances of the deep learning models, a few major challenges still remain: i) the complexity of the spatial-temporal framework limits the applications in practical scenarios, and ii) GNNs allow the flow of redundant information that causes over-smoothing and performance degradation. Recent studies have leveraged attention-embedded frameworks to resolve these issues, resulting in higher complexity and the analysis of redundant information~\cite{bansal2025attention,ali2025attention}. This motivates the design of a framework based on the state-space model, Mamba and the subgraph representation technique to offer a reliable traffic forecasting in ITS. The research
gaps that are yet to be addressed in this field are:

\begin{itemize}
    \item The temporal information plays a significant role in traffic speed forecasting. Most works utilized sequential models such as GRU, LSTM, and transformer to encapsulate the temporal details. Figure \ref{fig: Key challenges}(a) illustrates that the linear state-space Mamba model has fewer parameters than other models. It is challenging to incorporate the lightweight Mamba model into a spatial-temporal framework for temporal modelling. 

    \item Figure \ref{fig: Key challenges}(b) depicts that some traffic graph nodes show similar traffic trends over the time period, which indicates duplicate spatial information.  The redundant data hampers the prediction and increases model complexity. Such similar traffic patterns and flow of duplicate information lead to the learning framework for ambiguous traffic forecasting.     
\end{itemize}

To address the aforementioned issues, a spatial-temporal learning framework is proposed to predict traffic speed. The proposed model efficiently captures spatial-temporal information. GraphSAGE is incorporated to capture the spatial relationships, while the proposed subgraph representation technique mitigates the redundant information. The Bi-Mamba model is leveraged to encapsulate the temporal patterns. Moreover, the external features, such as weekdays, weekends, and holidays, are fed through a fully connected neural network to provide extra details for capturing the spatial-temporal information. Finally, the spatial-temporal information and processed external features are fused using the attention-based concatenation layer to forecast the traffic speed. All the contributions are summarized as follows:
\begin{itemize}
    \item We propose a graph and Mamba augmented framework to predict the traffic speed using the spatial-temporal information. GraphSAGE captures the spatial information using the subgraph representation, while the Bi-Mamba is incorporated to capture the temporal patterns. The external features are processed and concatenated with the spatial-temporal information using an attention mechanism.
    \item A subgraph representation technique based on the correlation of the nodes is incorporated into the GraphSAGE to extract the spatial information efficiently. It reduces the flow and processing of duplicate information. Moreover, the Bi-Mamba model is leveraged to extract the temporal trends. 
    \item A thorough experiment has been conducted on four traffic speed datasets, including METR-LA, PeMS-BAY, SZ-Taxi, and LOS-loop, to evaluate the model's performance, which outperforms the baseline models. Furthermore, the ablation study and complexity analysis demonstrate the effectiveness of each component and the robustness of the proposed model. 
\end{itemize}

The remaining paper is arranged as follows: Section \ref{related} describes the related work. Section \ref{problem} discusses the problem statement and state-space model. The details of the proposed model are discussed in Section \ref{methods}. Section \ref{exper} explains the experimental results. Section \ref{conclu} contains the conclusion of the paper and future work.

\begin{table}
\caption{Comparative analysis between all the baseline models and proposed methods for traffic analysis}
\label{Table: Comparative}
\resizebox{\textwidth}{!}{
\begin{NiceTabular}{|c|l|c|l|}
\hline
\textbf{Ref.}                                            & \multicolumn{1}{c|}{\textbf{Proposed Approach}}                                                                                                                                                                                                               & \textbf{\begin{tabular}[c]{@{}c@{}}Model \\ Architecture\end{tabular}}   & \multicolumn{1}{c|}{\textbf{Limitations}}                                                                                                                    \\ \hline
{[}26, 27{]}                                             & \begin{tabular}[c]{@{}l@{}}The traffic graph is segmented into a grid network to capture \\ spatial information using the CNN. The temporal models, such \\ as RNN, GRU, or transformer models, capture traffic trends.\end{tabular}                          & CNN, temporal models                                                     & \begin{tabular}[c]{@{}l@{}}The CNN has constraint in capturing the spatial details\\ from the non-grid traffic graph.\end{tabular}                           \\ \hline
{[}28, 29{]}                                             & \begin{tabular}[c]{@{}l@{}}The sequential models, like GRU and LSTM, encapsulate \\  temporal information using feedback loops.\\  Attention is engaged to emphasize all the hidden states.\end{tabular}                                                      & GRU, LSTM, Attention                                                     & \begin{tabular}[c]{@{}l@{}}The sequential models struggle to capture the spatial \\ information and long-term temporal features.\end{tabular}                \\ \hline
{[}30, 31{]}                                             & \begin{tabular}[c]{@{}l@{}}The transformer models engage a self-attention mechanism\\ to capture temporal information by focusing on all the\\ relevant states.\end{tabular}                                                                                  & Transformer                                                              & \begin{tabular}[c]{@{}l@{}}It suffers from the computational overhead and failed to\\ encapsulate the spatial details.\end{tabular}                          \\ \hline
{[}32, 33{]}                                             & \begin{tabular}[c]{@{}l@{}}GNN captures non-grid spatial information while sequential\\  model extracts temporal details.\end{tabular}                                                                                                                        & Standard GNN, sequential models                                          & \begin{tabular}[c]{@{}l@{}}Standard GNNs suffer from generalization due to\\ the transductive learning and allows the duplicate \\ information\end{tabular}  \\ \hline
{[}35{]}                                                 & \begin{tabular}[c]{@{}l@{}}GraphSAGE employs inductive learning to capture the \\ spatial information and Bi-GRU captures long-term temporal\\ infromation.\end{tabular}                                                                                      & GraphSAGE, Bi-GRU                                                        & \begin{tabular}[c]{@{}l@{}}All the redundant nodes are considered during the graph\\ formation and the Bi-GRU fails in parallel processing\end{tabular}      \\ \hline
{[}39, 40{]}                                             & \begin{tabular}[c]{@{}l@{}}BFS, DFS, Random Walk, and Kalman filtering-based GNN\\ are incorporated to capture topological information while \\ Mamba captures the temporal information.\end{tabular}                                                         & Node-Embedding Algorithms,  Mamba                                        & \begin{tabular}[c]{@{}l@{}}The duplicate information is embedded during aggregation \\ and they limit applications due to transductive learning. Mamba \\ suffers from capturing the global context. \end{tabular} \\ \hline
\begin{tabular}[c]{@{}c@{}}Proposed\\ Model\end{tabular} & \begin{tabular}[c]{@{}l@{}}Subgraph is designed to discard duplicate details, \\ while GraphSAGE captures spatial information through \\ inductive learning. Bi-Mamba encapsulates long-term temporal\\ information through parallel processing.\end{tabular} & \begin{tabular}[c]{@{}c@{}}Subgraph, GraphSAGE, and\\ Mamba\end{tabular} & \begin{tabular}[c]{@{}l@{}}Subgraph is formed using the static correlation between the \\ nodes. Mamba struggles to capture temporal details from short-term sequence.\end{tabular}                                                \\ \hline
\end{NiceTabular}
}
\end{table}

\section{Related Work}
\label{related}
\subsection{Traffic Speed Prediction}
Earlier, Kalman filter~\cite{deshpande2025physics}, Markov-chain-based~\cite{shin2019ego} statistical models were employed to forecast the traffic speed. They entirely rely on the statistical properties of the prior data. However, they struggle to capture non-linear spatial-temporal information from the traffic data. Later, a machine learning model, SVM, and a standard neural network were utilized to process the highly non-linear traffic data~\cite{abbas2025hybrid,harrou2024enhancing}. Nevertheless, they failed to achieve encouraging performance in traffic speed prediction. With the abundance of available data and computational support, CNN and RNN were leveraged to predict traffic speed using spatial-temporal information~\cite{yao2018deep,xu2022high}. CNN is efficient in capturing spatial information from the grid data, while RNN and its variants efficiently extract temporal information. However, CNN is not suitable for capturing spatial details from a non-grid traffic network. RNNs and their variants suffer from long-term dependencies and are also not parallel trainable. Later, the attention mechanism is incorporated with sequential models, such as LSTM and GRU, to predict traffic speed~\cite{huang2022periodic, yang2024multistep}. Moreover, an efficient self-attention-based transformer model is also engaged to capture the spatial-temporal information~\cite{hu2023multi,zhang2022temporal}. However, attention-based models and transformers are well enough to encapsulate the temporal information but struggle to capture spatial information from the traffic graph and suffer from computational overhead. Finally, GNN offers a suitable solution for capturing spatial information from non-grid traffic data. A generalized framework is established by using GNN and any sequential models to predict the traffic speed~\cite{murgod2024survey,kazmi2026spatio,choudhary2026optimized,11735337}. Ali et al. proposed an attention-driven GNN-based framework to predict traffic speed, efficiently capturing spatial-temporal information~\cite{ali2025attention}. Diao et al. also incorporated an attention mechanism with GNN to precisely capture spatial information~\cite{10716245}. 
However, sequential models in GNN-embedded frameworks suffer from long-term dependencies and a constraint on parallel training. Hence, linear state space models are essential for reducing model complexity and training time. 
\subsection{Dynamic Linear Models}
The State Space Model (SSM) is primarily used to analyse dynamic systems by representing complex, higher-order derivatives as lower-order ones~\cite{luttinen2014linear}. Later, the SSM is simplified to a structured SSM (S4) by converting the state matrix into a sum of low-rank and simple terms~\cite{smith2022simplified}. Thereafter, the S4 model provides better results and computational speed. However, it is not time-invariant and struggles to capture sequential information effectively. The Mamba model introduces the selective scan mechanism with the S4 model to enhance efficiency in processing sequential information and reduce training time~\cite{gu2024mamba}. The selective scan basically transforms the parameters of S4 into input-dependent parameters. The Mamba model is leveraged in various domains for sequential data analysis, including computer vision, 3D point clouds, and spectral analysis. Later, Mamba is also incorporated to study the spatial-temporal information. Different versions of Mamba models, such as  STG-Mamba~\cite{li2024stg}, SpoT-Mamba~\cite{choi2024spot}, and other variants, are utilized for traffic prediction using spatial-temporal information. Hence, the Bi-Mamba model is incorporated into the proposed framework to efficiently capture temporal information while reducing computational complexity. Moreover, subgraph representation is introduced for the original traffic graph to reduce the flow of duplicate information and training time. Table \ref{Table: Comparative} describes the summary of the existing works for traffic speed forecasting. 
\section{Preliminaries}
\label{problem}
\subsection{Problem Definition} 
Traffic speed forecasting involves predicting traffic speed in advance using historical traffic data. Given the traffic graph $G=\{V, E\}$ and input data $X$ for prior $T$ intervals, this paper aims to learn a function $f$ with parameters $\theta$ for the traffic speed in advance $T^\prime$ time spans, as expressed in Equation \ref{problems}.
\begin{equation}
\label{problems}
   [ X_{t+1}, X_{t+2}, ..., X_{t+T^\prime}] = f_\theta( X_{t-T+1},..., X_{t-1}, X_{t}, G)
\end{equation}
where $t$ denotes the current timestamp. $\{X_{t+1}, X_{t+2}, ..., X_{t+T^\prime}\}$ indicates the traffic speed for next $T^\prime$ time intervals.
\subsection{State Space Model}
The State Space Model (SSM) is usually leveraged to illustrate the state-changing mechanism in dynamic systems. The mathematical expression of the SSM model can be represented in Equations $\ref{ssm-1}-\ref{ssm-2}$.
\begin{equation}
\label{ssm-1}
    h^\prime (t) = A h(t) + Bx(t)
\end{equation}
\begin{equation}
\label{ssm-2}
  y(t) = Ch(t) + Dx(t) 
\end{equation}
where $h(t) \in \mathbf{R}^n$ denotes the hidden state, and $h^\prime (t) \in \mathbf{R}^n$ is the derivative of hidden state, $h(t)$ with time, $t$. $x(t) \in \mathbf{R}^n$ and $y(t)\in \mathbf{R}^n$ are the input and output signal respectively. $n$ denotes the size of the states. Moreover, $A\in \mathbf{R}^{n \times n}$, $B\in \mathbf{R}^{n \times 1}$, and $C\in \mathbf{R}^{n \times 1}$ are state transition matrix and two projection matrices. $D \in \mathbf{R}^{n \times 1}$ indicates the residual connection. However, a computer system can only analyze the discrete signal. Therefore, the SSM model is required to be discretized. Gu et al. proposed a zero-order hold method to convert a continuous signal into a discrete signal ~\cite{gu2024mamba}. They leveraged $\Delta$ to convert the continuous valued SSM's parameters, $A$ and $B$, to discrete values, $\bar{A}$ and $\bar{B}$ expressed in Equations $\ref{ssm-3}-\ref{ssm-4}$.
\begin{equation}
\label{ssm-3}
    \bar{A}= exp(\Delta A)
\end{equation}
\begin{equation}
\label{ssm-4}
\bar{B} = (\Delta A)^{-1} (exp(\Delta A)-I) \Delta B
\end{equation}
After these conversions, the mathematical expression of the SSM model can be illustrated as:
\begin{equation}
\label{ssm-5}
    h^\prime (t) = \bar{A} h(t) + \bar{B}x(t)
\end{equation}
\begin{equation}
\label{ssm-6}
  y(t) = Ch(t)
\end{equation}
After the discretizations processes, the operations of the SSM model can be considered as convolution processes represented in Equations $\ref{ssm-7}-\ref{ssm-8}$.
\begin{equation}
\label{ssm-7}
    y = x*\bar{K}
\end{equation}
\begin{equation}
\label{ssm-8}
   \bar{K} = (C\bar{B}, C \bar{A}\bar{B}, ..., C \bar{A}^{L-1}B)
\end{equation}
where $\bar{K} \in \mathbf{R}^L$ denotes the structured convolution operation and $L$ is the length of sequence. 
\begin{figure*}
    \includegraphics[width=\textwidth]{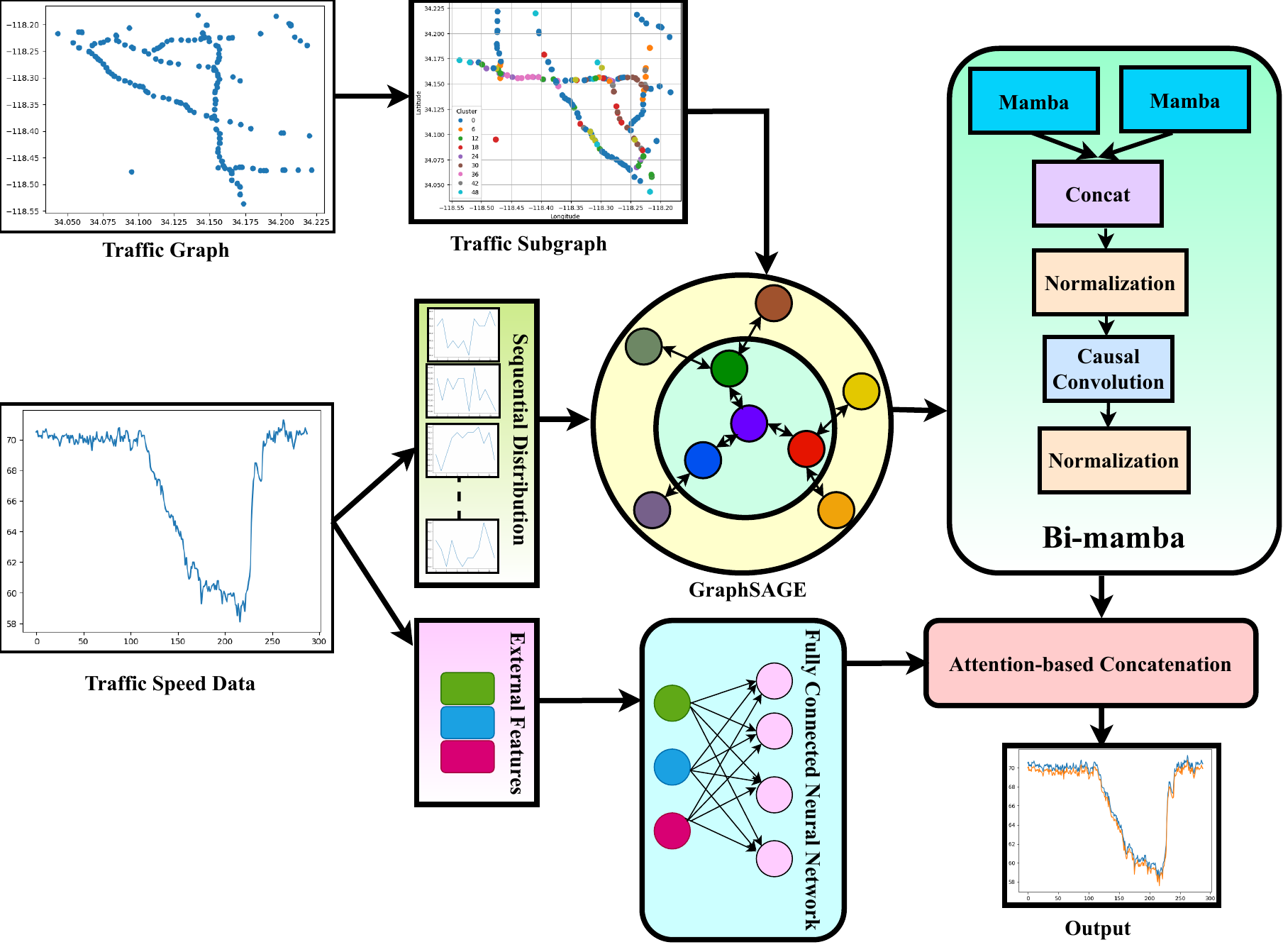}
    \caption{Proposed Framework. A subgraph is formed by utilizing the correlation between nodes to effectively capture spatial information. A GraphSAGE encapsulates the spatial information, while the Mamba model is incorporated to extract the temporal patterns. The external features are combined with spatial-temporal details using an attention mechanism to forecast the traffic speed. }
    \label{fig:proposed framework}
\end{figure*}
\subsection{Mamba}
The SSM model suffers from the generalization issue in the sequential analysis due to its time-invariant properties. The Mamba model is specially designed with a selective scan mechanism to overcome this limitation. The selective scan mechanism makes all parameters input-dependent. The Mamba model projects parameters, $B$, $C$, and $\Delta$ to input, $X \in \mathbf{R}^{B \times L \times D}$. The projected parameters can be expressed as:
\begin{equation*}
\label{ssm-9}
    B = Projection_B(X)
\end{equation*}
\begin{equation*}
\label{ssm-10}
        C = Projection_C (X)
\end{equation*}
\begin{equation}
\label{ssm-11}
    \Delta = \tau \Delta (Parameter + Projection_\Delta(X))
\end{equation}
where $B \in  \mathbf{R}^{B \times L \times N}$ , $C \in  \mathbf{R}^{B \times L \times N} $, and $\Delta \in  \mathbf{R}^{B \times L \times D}$ are computed from the input sequence X.
\section{Methodology}
\label{methods}
\subsection{Overview}
This paper aims to forecast the traffic speed of the next hour, $X[t:t+h]$, using the traffic information of the previous hour, $X[t-T+1:t]$, where $t$, $T$, and $h$ are the current time, previous time steps and future time intervals, respectively. Figure \ref{fig:proposed framework} depicts the structure of the graph-based framework to predict the traffic speed. GraphSAGE is incorporated to encapsulate spatial information, while the selective state-space model, Bi-Mamba, captures temporal details. The subgraph $S_G=\{V^\prime, E^\prime\}$, representing the original traffic graph $G=\{V, E\}$, is designed to reduce duplicate flow of information, thereby facilitating effective node embeddings that aid in capturing spatial information efficiently. The proposed learning framework significantly reduces training and inference times, yielding encouraging results on the four traffic speed datasets. The detailed description of subgraph formation, GraphSAGE, and Bi-Mamba are illustrated in the following sections. 
\subsection{Subgraph Representation}
\begin{figure*}
   \resizebox{\textwidth}{!}{
\begin{subfigure}[t]{0.5\textwidth}
       \includegraphics[width=\textwidth]{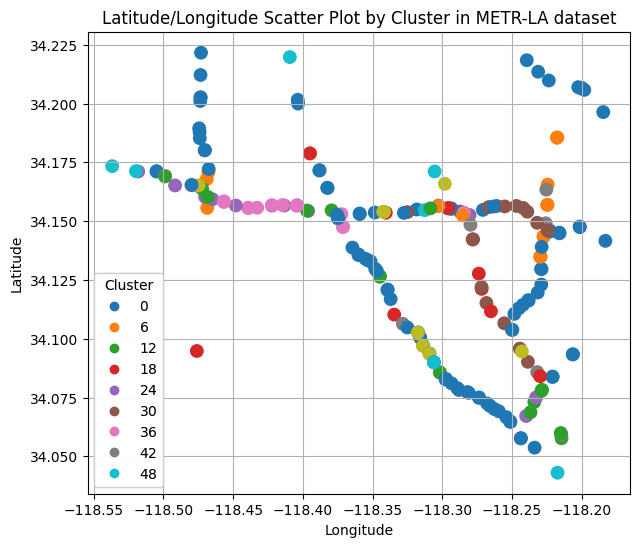}

\caption{Cluster of nodes on the METR-LA dataset}
\label{fig:Cluster_METR-LA}
\end{subfigure}\hfill
   \hspace{0.1\textwidth}
\begin{subfigure}[t]{0.5\textwidth}
         \includegraphics[width=\textwidth]{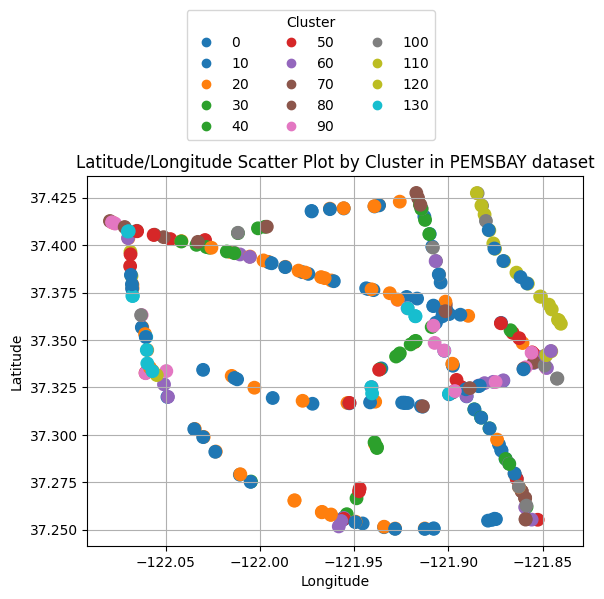}
  \caption{Cluster of nodes on the PEMSBAY dataset}
  \label{fig:Cluster_PEMSBAY}
\end{subfigure}
   \hspace{0.1\textwidth}
\begin{subfigure}[t]{0.5\textwidth}
        \includegraphics[width=\textwidth]{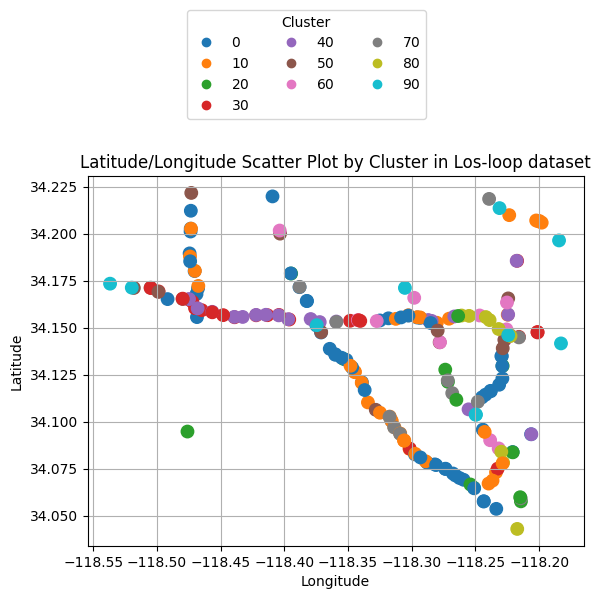}
  \caption{Cluster of nodes on the Los-loop dataset}
  \label{fig:Cluster_los}
\end{subfigure}
}
\medskip

\caption{Different cluster formations on the three datasets}
\label{fig: Cluster_Dataset}

\end{figure*}

GNN is specifically designed to capture spatial information from non-Euclidean data. GNN entirely relies on the structure of the graph and the propagation of messages from the neighbors. Most GNNs suffer from the redundant flow of information and similar node embeddings, which causes the over-smoothing issue and computational redundancy~\cite{bose2023can}. In the traffic graph, a significant number of nodes exhibit a similar traffic flow pattern. Therefore, a subgraph is proposed to represent 
\begin{algorithm}
\caption{Subgraph formation using the correlation of the nodes}
\label{Algo:1}
\begin{algorithmic}[1]
    \REQUIRE The original adjacency matrix, $A$, the traffic speed dataset, $df$ \\
    \ENSURE The adjacency of subgraph, $A^{\prime}$ and the features matrix of subgraph, $F$\\
    
   \STATE{$cluster=np.zeros(num\_nodes)-1$} 
   \STATE{$arr=df.corr().values$}  
   \STATE{$count=-1 $} 
   \FOR{$i= 1,..., num\_nodes$} 
   \STATE{$a=np.where(arr[i]>threshold)[0]$} 
   \STATE{$flag=0$}  
   \FOR{$j \in a$}
        \IF{$ cluster[j] == -1$} 
        \STATE{$cluster[j]=count+1$} 
        \STATE{$flag=1$}  
        \ENDIF
   \ENDFOR
   \IF{$flag==1$}
   \STATE{$count=count+1$}  
   \ENDIF
   \ENDFOR
    \STATE{$cluster\_adjacency=np.zeros((num\_nodes,$\\$len(list(set(cluster)))))$} 
    \FOR{$i=1,..., num\_nodes$}
    \STATE{$cluster\_adjacency[i][cluster[i]]=1 $} 
    \ENDFOR
   \STATE{$CT= cluster\_adjacency.transpose() $} 
    \STATE{$inter=np.matmul(CT,adj)$}  
   \STATE{$A^{\prime} = np.matmul(inter,cluster\_adjacency)$} 
   \STATE{$F=df.values.transpose()$} 
\STATE{$F= np.matmul(CT, F)$} 
\FOR{$i=1,..., F.shape[0] $}
    \STATE{$F[i]=F[i]/np.sum(CT,axis=1)[i]$} 
\ENDFOR
  \STATE {$\text{\textbf{return} $A^{\prime}$, $F$ }$}
\end{algorithmic}
\end{algorithm}
the whole traffic graph using the Pearson correlation of the nodes. The highly co-related nodes construct different clusters, $C_i = \{V_1, V_2, ..., V_j \ | \ abs(\ corr\_score \ (V_i, V_j)) > 0.8 \}$ based on the corelation score, ${corr\_score}$. Figure \ref{fig: Cluster_Dataset} depicts the cluster formation on different datasets. The clusters are considered as nodes to form a subgraph, $S_G=\{V^\prime | V_i^\prime= C_i \}$ where $V^\prime$ indicates the nodes of the subgraph. Then, a matrix, $cluster\_ adjacency$ is utilized to contain the mapping information of original nodes to the cluster. This matrix interacts with the original adjacency and generates another linking matrix, $A_C$. Finally, the connection between the nodes of the subgraph is established by interchanging the information of $A_C$. The subgraph adjacency, $A_S$, can be expressed in Eqn \ref{eqn: cluster_A}.
\begin{equation}
\label{eqn: cluster_A}
    A_S = A_C \times A_C^T
\end{equation}
Furthermore, the features of the nodes of the subgraph, $S_G$, are estimated by averaging the features of all the nodes present in the cluster. The features, $S_F$, of the subgraph are represented in Eqn \ref{eqn: cluster_B}.
\begin{equation}
\label{eqn: cluster_B}
    S_{F_i} = \sum_{j \in C_i} F_{ij}
\end{equation}
where $F_{ij}$ denotes the features of $j^{th}$ node in $i^{th}$ cluster. Algorithm \ref{Algo:1} describes the procedure of adjacency formation and features estimation of the subgraph. 
\subsection{GraphSAGE}
GNN and its popular version, GCN, are widely utilized to capture the spatial relationships between the nodes of the traffic network. They obtained encouraging results in traffic forecasting. However, the above-mentioned GNNs are transductive in nature, which limits their applicability in practical scenarios. Therefore, an inductive variant of GNN, GraphSAGE, is incorporated to effectively capture spatial information. It aggregates the information from the immediate neighbors and concatenates the aggregated information with the previous information of the source node. Finally, the concatenated details are passed through the fully connected neural network with a non-linear activation function for efficient node embeddings. All the operations are illustrated in Eqn \ref{eqn:3}. 
\begin{equation}
\label{eqn:3}
    H^{l+1}= \sigma ([H^{l} || A H^{l}]W^{l+1})
\end{equation}
where $H^{l+1}$ is the node embeddings of $(l+1)^{th}$ layer and the symbol $\sigma$ denotes the non-linear activation function. $W^{l+1}$ and $A$ indicate the weight matrix and adjacency matrix, respectively. In GNN, the spatial information representation will be more accurate and effective as the number of layers or hops increases. In this paper, three layers of GraphSAGE are leveraged to capture the spatial information using the subgraph described in the previous section for traffic speed forecasting. The spatial feature extraction using the three layers of GraphSAGE is illustrated in Equations $\ref{eqn:4}-\ref{eqn:6}$.
\begin{equation}
\label{eqn:4}
    H^l = \sigma([{H^{l-1} \ || \  ( A^{\prime} H^{l-1} )}]W^l ) 
\end{equation}
\begin{equation}
\label{eqn:5}
    H^{l+1} = \sigma([{H^l \ || \  (A^{\prime} H^l )}]W^2)
\end{equation}
\begin{equation}
\label{eqn:6}
    H^{l+2} = \sigma([{H^{l+1} \ || \  ( A^{\prime} H^{l+1} )}]W^3)   
\end{equation}
where $A^{\prime}$ is the adjacency of the subgraph that is generated using Algorithm \ref{Algo:1}. $H^{l+2}$ is the output of the GraphSAGE network. $W^l$ is the weight matrix of $l^{th}$ layer. 
\subsection{Bi-Mamba}
Temporal information is crucial to forecast the traffic speed. Most existing methods exploit the GRU, LSTM, and transformer for sequential details. However, these models have comparatively more parameters and struggle to meet the deployment criteria. Figure \ref{fig: Key challenges}a illustrates the parameter analysis of different models. Hence, a selective linear state-space model, Mamba, is introduced to capture the temporal information with fewer parameters. Mamba restricts its power by processing the input, $X[t-T:t]$, in one direction. Therefore, bi-directional Mamba (Bi-Mamba) is leveraged to analyse the input, $X[t-T:t]$, in both directions. Initially, input is passed through Mamba in both directions to capture temporal information effectively. The forward and backward operations of the Bi-Mamba model can be represented in Equations $\ref{eqn:7}-\ref{eqn:8}$.
\begin{equation}
    \label{eqn:7}
    Y_{fwd} = Mamba (X)
\end{equation}
\begin{equation}
    \label{eqn:8}
    Y_{bwd} = Mamba (inverse(X))
\end{equation}
where $Y_{fwd}$ and $Y_{bwd}$ are the outputs of forward and backward directions of Bi-Mamba by assessing the inputs, $X$, in two different ways. Then the two outputs are concatenated and added to the input to avoid the vanishing gradient issue. 
\begin{equation}
    \label{eqn:9}
    Y\_Mamba= X + (Y_{fwd} || Y_{bwd})
\end{equation}
where $Y\_Mamba$ indicates the output of the Bi-Mamba. The output, $Y\_Mamba$ is further normalized and passed through causal convolution to refine the output illustrated in Eqn \ref{eqn:10}.
\begin{equation}
    \label{eqn:10}
    Y\_Mamba= nomalize(conv1d (normalize(Y\_Mamba)))
\end{equation}
where $Y\_Mamba$ is the final spatial-temporal information extracted by subgraph-driven GraphSAGE and Bi-Mamba.
\begin{algorithm}
\caption{Training Procedure of the proposed model}
\label{Algo:2}
\begin{algorithmic}[1]
    \REQUIRE The prior traffic speed data, $P_{Data}$, subgraph adjacency, $A^\prime$, features, $F$, and cluster map, $C_{map}$
    \ENSURE The parameters of the proposed model, $\theta$\\
    \STATE{$X\_seq, X\_external = Data\_preprocesing (P_{Data})$}
    \FOR{$epoch =1, ..., num\_epoch$}
    \FOR{$batch= 1,..., num\_batch$}
    \STATE{$H^0 = F$}
    \FOR{ $l=1,..., num\_layers$}
    \STATE{$ H^l = \sigma([{H^{l-1} \ || \  ( A^{\prime} H^{l-1} )}]W^l)$} 
    \ENDFOR
    \STATE{$spatial\_info = H^l \times C_{map}$}
    \FOR{$seq=1,..., seq\_length$}
       \STATE{$Y\_Mamba = Bi-Mamba (spatial\_info)$} 
    \ENDFOR
    \STATE{$Ex\_info= W\_ex \times X\_external+ B\_ex $}
    \STATE{$Y\_concat= atttention\_concatenate (Y\_Mamba, $ \\ $Ex\_info)$}
    \STATE{$\hat{Y}= W\_final \times Y\_concat + b\_final$}
    \STATE{$calculate \ the\  Huber \ loss \ using \ the \ Eqn \ \ref{eqn:14} \ by \ $ \\ $ taking \ \hat{Y}$}
    \STATE{$Update \ model \ parameters, \theta \ using \ Adam$ \\ $ optimizer$}
    \ENDFOR
    \ENDFOR

  \STATE {$\text{\textbf{return} the parameters, $\theta$ }$}
\end{algorithmic}

\end{algorithm}
\subsection{External Features}
External events significantly impact the traffic speed. Normally, traffic speeds increase during peak hours on weekdays. On the other hand, traffic speeds decrease again and return to normal on weekends. The external events can be categorized into two parts: i) expected events, such as Music programs, office hours, traffic signals, etc., ii) unexpected events (traffic accidents, emergency events, etc.). Weekdays, weekends, and holidays are considered external features that provide extra hints about the traffic patterns to the model. The external features are fed through a fully connected neural network to capture additional details represented in Eqn \ref{eqn:11}. 
\begin{equation}
\label{eqn:11}
    Ex\_info= W \times External\_features + B
\end{equation}
where $Ex\_info$ denotes the output of the fully connected network, and $W$ is the weight matrix. $External\_features$ indicates the above-mentioned three external attributes, and $B$ is the bias.

Furthermore, spatial-temporal information, $Y\_Mamba$ and additional information, $Ex\_info$, are fused together using an attention mechanism and passed through a fully connected neural network to predict the traffic speed, $Y$. The final output, $Y$ can be represented in Equations $\ref{eqn:12}-\ref{eqn:13}$.
\begin{equation}
\label{eqn:12}
    Y\_concat= (atttention\_concatenate (Y\_Mamba, Ex\_info)) 
\end{equation}
\begin{equation}
\label{eqn:13}
    Y= W\_final \times Y\_concat + b\_final
\end{equation}
where $Y\_concat$ is the output after the attention-based concatenation operation, $attention\_concatenate$. $W\_final$ and $b\_final$ are the weight and bias at the prediction layer. 

\subsection{Model Training }
The proposed model is trained using the Huber loss function, as the traffic speed forecasting is designed as a regression task. The Huber loss behaves as Mean Squared Error (MSE) for small errors and Mean Absolute Error (MAE) for large errors to avoid the affects of outliers. The Huber loss can be expressed mathematically in Equation \ref{eqn:14}. 
\begin{equation}
\label{eqn:14}
L_\delta(a) =
\begin{cases}
\frac{1}{2}a^{2}, & \text{if } |a| \le \delta \\
\delta\left( |a| - \frac{1}{2}\delta \right), & \text{otherwise}
\end{cases}
\end{equation}	
where $a = Y - \hat{Y}$ is the difference between the actual and predicted traffic speeds, $Y$ and $\hat{Y}$. $\delta$ is the threshold value to control the transition point of MSE and MAE. In our case, the $\delta$ value is finalized at 1 after hyperparameter tuning. Algorithm \ref{Algo:2} describes the training process of the proposed model.

\section{Experimental Results}
\label{exper}
\subsection{Dataset Description}
The performance of the proposed model is evaluated on four traffic speed datasets: PeMS-BAY~\cite{li2017diffusion}, METR-LA~\cite{jagadish2014big}, SZ-Taxi~\cite{zhao2019t}, and Los-loop~\cite{zhao2019t}. Data points are collected at 5-minute intervals in all datasets, except for the SZ-Taxi, where data are gathered at 15-minute intervals. All the datasets contain adjacency matrices that describe the relationships between the road segments. METR-LA contains data from $1^{st}$ March, $2012$ to $30^{th}$ June, $2012$ in Los Angeles County. Similarly, the data was collected from $1^{st}$ January, $2017$ to $30^{th}$ June, $2017$ in the San Francisco Bay Area for the PeMS-BAY dataset. SZ-Taxi consists of taxi trajectory data points from $1^{st}$, January to $31^{st}$ January, $2015$ in Luohu District, Shenzhen. Los-loop includes data from $1^{st}$ March, 2012 to $7^{th}$ March, 2012 in  Los Angeles County. The data is normalized using the Standard Scaler technique.  
\subsection{Experimental Settings}
The experiments are conducted on 12th Gen Intel(R) Core(TM) i9-12900 2.40 GHz processor with an enabled NVIDIA RTX A2000 GPU memory and
64 GB RAM. The previous hour's traffic data is considered as input to forecast the traffic speed for the next hour. Hyperparameters play a crucial role in the performance improvement of the proposed model. The Bi-Mamba is utilized to capture the long-term temporal information while the memory embedding dimension is finalized at $32$. The batch size of the model is fixed at $64$. The proposed model is trained for 100 epochs with the learning rate of $0.001$. 

Moreover, Root Mean Square Error (RMSE), Mean Absolute Error (MAE), and Mean Percentage Error (MAPE) are leveraged to evaluate the performance of the proposed model on the above-mentioned datasets. All the performance metrics are expressed as follows:
\begin{equation}
    MAE=\frac{1}{p}\sum_{i=1}^p(Y_i-\hat{Y_i})
\end{equation}
\begin{equation}
    RMSE=\sqrt {\frac{1}{p} \sum_{i=1}^p(Y_i-\hat{Y_i})^2}
\end{equation}
\begin{equation}
   MAPE=\frac{1}{p} \sum_{i=1}^p \frac{Y_i-\hat{Y_i}}{Y_i}
\end{equation}
where $Y_i$ and $\hat{Y_i}$ denote the actual and expected traffic speed of $i^{th}$ sample. $p$ is the number of samples in the dataset. 
\subsection{Comparative Analysis}
Table \ref{Table:1} illustrates the prediction results of the baseline models and the proposed method on both METR-LA and PeMS-BAY datasets. The GNN-based spatial-temporal models, such as OGCRNN, GWN, Z-GCNETs, AGCRN, TRL-DAG, 
\begin{table}[!ht]
\centering
\caption{Performance analysis between the proposed model and baseline models on PeMS-BAY and METR-LA for the next-hour time interval}
\label{Table:1}
\resizebox{\textwidth}{!}{
\begin{NiceTabular}{|c|ccc|ccc|}
\hline
\multirow{2}{*}{Models} & \multicolumn{3}{c|}{METR-LA}                                                            & \multicolumn{3}{c|}{PeMS-BAY }                                                           \\ \cline{2-7} 
                        & \multicolumn{1}{c|}{MAE}           & \multicolumn{1}{c|}{RMSE}          & MAPE (\%)     & \multicolumn{1}{c|}{MAE}           & \multicolumn{1}{c|}{RMSE}          & MAPE (\%)     \\ \hline
VAR     ~\cite{qin2011rise}                & \multicolumn{1}{c|}{6.52}          & \multicolumn{1}{c|}{10.11}         & 15.80         & \multicolumn{1}{c|}{2.93}          & \multicolumn{1}{c|}{5.44}          & 6.50          \\ \hline
SVR ~\cite{smola2004tutorial}                    & \multicolumn{1}{c|}{6.72}          & \multicolumn{1}{c|}{13.76}         & 16.70         & \multicolumn{1}{c|}{3.28}          & \multicolumn{1}{c|}{7.08}          & 8.00          \\ \hline
ARIMA    ~\cite{comert2013online}               & \multicolumn{1}{c|}{6.90}          & \multicolumn{1}{c|}{13.23}         & 17.40         & \multicolumn{1}{c|}{3.38}          & \multicolumn{1}{c|}{6.50}          & 8.30          \\ \hline
LSTM  ~\cite{sutskever2014sequence}                  & \multicolumn{1}{c|}{4.37}          & \multicolumn{1}{c|}{8.69}          & 13.20         & \multicolumn{1}{c|}{2.37}          & \multicolumn{1}{c|}{4.96}          & 5.57          \\ \hline
GCRN ~\cite{seo2018structured}                   & \multicolumn{1}{c|}{4.32}          & \multicolumn{1}{c|}{8.48}          & 13.05         & \multicolumn{1}{c|}{2.40}          & \multicolumn{1}{c|}{5.36}          & 5.89          \\ \hline
STGCN   ~\cite{yu2017spatio}                & \multicolumn{1}{c|}{4.59}          & \multicolumn{1}{c|}{9.40}          & 12.70         & \multicolumn{1}{c|}{2.49}          & \multicolumn{1}{c|}{5.69}          & 5.79          \\ \hline
DCRNN    ~\cite{li2017diffusion}               & \multicolumn{1}{c|}{3.60}          & \multicolumn{1}{c|}{7.59}          & 10.50         & \multicolumn{1}{c|}{2.07}          & \multicolumn{1}{c|}{4.47}          & 4.90          \\ \hline
ASTGCN(r)    ~\cite{guo2019attention}           & \multicolumn{1}{c|}{6.51}          & \multicolumn{1}{c|}{12.52}         & 11.64         & \multicolumn{1}{c|}{2.61}          & \multicolumn{1}{c|}{5.42}          & 6.00          \\ \hline
OGCRNN      ~\cite{zhang2021graph}            & \multicolumn{1}{c|}{3.98}          & \multicolumn{1}{c|}{7.80}          & 11.35         & \multicolumn{1}{c|}{2.16}          & \multicolumn{1}{c|}{4.77}          & 5.12          \\ \hline
STSGCN  ~\cite{song2020spatial}                & \multicolumn{1}{c|}{5.06}          & \multicolumn{1}{c|}{11.66}         & 12.91         & \multicolumn{1}{c|}{2.26}          & \multicolumn{1}{c|}{5.21}          & 5.40          \\ \hline
GWN    ~\cite{wu2019graph}                 & \multicolumn{1}{c|}{4.43}          & \multicolumn{1}{c|}{8.97}          & 13.64         & \multicolumn{1}{c|}{2.35}          & \multicolumn{1}{c|}{5.43}          & 5.78          \\ \hline
Z-GCNETs   ~\cite{bai2020adaptive}             & \multicolumn{1}{c|}{4.83}          & \multicolumn{1}{c|}{11.57}         & 12.04         & \multicolumn{1}{c|}{1.98}          & \multicolumn{1}{c|}{4.53}          & 4.60          \\ \hline
AGCRN      ~\cite{chen2021z}             & \multicolumn{1}{c|}{4.97}          & \multicolumn{1}{c|}{11.74}         & 12.62         & \multicolumn{1}{c|}{2.02}          & \multicolumn{1}{c|}{4.69}          & 4.70          \\ \hline
TRL-DAG ~\cite{chen2025temporal}                & \multicolumn{1}{c|}{3.55}          & \multicolumn{1}{c|}{7.37}          & 10.28         & \multicolumn{1}{c|}{1.92}          & \multicolumn{1}{c|}{4.50}          & 4.56          \\ \hline
Proposed model          & \multicolumn{1}{c|}{\textbf{3.34}} & \multicolumn{1}{c|}{\textbf{6.81}} & \textbf{9.25} & \multicolumn{1}{c|}{\textbf{1.22}} & \multicolumn{1}{c|}{\textbf{2.19}} & \textbf{1.99} \\ \hline
\end{NiceTabular}
}
\end{table}
\begin{table}[!ht]
\centering
\caption{Performance analysis between the proposed model and baseline models on SZ-TAXI and LOS-loop for the next hour time interval}
\label{Table:2}
\resizebox{\textwidth}{!}{
\begin{NiceTabular}{|c|ccc|ccc|}
\hline
\multirow{2}{*}{Models} & \multicolumn{3}{c|}{SZ-TAXI}                                                                 & \multicolumn{3}{c|}{LOS-loop}                                                                 \\ \cline{2-7} 
                        & \multicolumn{1}{c|}{MAE}             & \multicolumn{1}{c|}{RMSE}            & MAPE (\%)      & \multicolumn{1}{c|}{MAE}             & \multicolumn{1}{c|}{RMSE}            & MAPE (\%)       \\ \hline
GCN      ~\cite{kipf2016semi}               & \multicolumn{1}{c|}{4.48}          & \multicolumn{1}{c|}{6.04}          & 27.04          & \multicolumn{1}{c|}{6.27}          & \multicolumn{1}{c|}{9.27}          & 17.30           \\ \hline
GRU          ~\cite{cho2014properties}           & \multicolumn{1}{c|}{3.37}          & \multicolumn{1}{c|}{4.56}          & 16.00          & \multicolumn{1}{c|}{4.74}          & \multicolumn{1}{c|}{8.24}          & 13.87           \\ \hline
TGCN    ~\cite{zhao2019t}                & \multicolumn{1}{c|}{3.05}          & \multicolumn{1}{c|}{4.34}          & 16.31          & \multicolumn{1}{c|}{4.45}          & \multicolumn{1}{c|}{7.23}          & 12.46           \\ \hline
GWN     ~\cite{van2016wavenet}                & \multicolumn{1}{c|}{3.33}          & \multicolumn{1}{c|}{4.75}          & 16.51          & \multicolumn{1}{c|}{4.35}          & \multicolumn{1}{c|}{7.49}          & 15.26           \\ \hline
STGCN        ~\cite{zhao2019t}           & \multicolumn{1}{c|}{2.76}          & \multicolumn{1}{c|}{4.13}          & 17.20          & \multicolumn{1}{c|}{4.24}          & \multicolumn{1}{c|}{7.49}          & 13.45           \\ \hline
ASTGCN  ~\cite{guo2019attention}                & \multicolumn{1}{c|}{2.83}          & \multicolumn{1}{c|}{4.27}          & 17.17          & \multicolumn{1}{c|}{4.38}          & \multicolumn{1}{c|}{7.90}          & 13.02           \\ \hline
MTGNN ~\cite{wu2020connecting}                  & \multicolumn{1}{c|}{2.69}          & \multicolumn{1}{c|}{4.13}          & 17.09          & \multicolumn{1}{c|}{4.56}          & \multicolumn{1}{c|}{7.05}          & 12.50           \\ \hline
UAT-GCN/E  ~\cite{qian2024uncertainty}             & \multicolumn{1}{c|}{2.69}          & \multicolumn{1}{c|}{4.07}          & 16.46          & \multicolumn{1}{c|}{4.42}          & \multicolumn{1}{c|}{7.21}          & 12.71           \\ \hline
UAT-GCN/A   ~\cite{qian2024uncertainty}            & \multicolumn{1}{c|}{2.70}          & \multicolumn{1}{c|}{4.14}          & 16.09          & \multicolumn{1}{c|}{4.38}          & \multicolumn{1}{c|}{7.34}          & 12.08           \\ \hline
UAT-GCN ~\cite{qian2024uncertainty}               & \multicolumn{1}{c|}{2.67}          & \multicolumn{1}{c|}{4.06}          & 16.14          & \multicolumn{1}{c|}{3.91}          & \multicolumn{1}{c|}{6.91}          & 11.25           \\ \hline
Proposed model          & \multicolumn{1}{c|}{\textbf{2.39}} & \multicolumn{1}{c|}{\textbf{3.94}} & \textbf{15.84} & \multicolumn{1}{c|}{\textbf{3.09}} & \multicolumn{1}{c|}{\textbf{5.12}} & \textbf{6.70} \\ \hline
\end{NiceTabular}
}
\end{table}
and the proposed model, yield better results than other statistical models, including VAR, SVR, ARIMA, and LSTM, as they efficiently capture traffic trends for both datasets. The proposed model achieves 5.92\%, 7.6\%, and 10.02\% lower MAE, RMSE, and MAPE values than the baseline model, TRL-DAG on METR-LA. Similarly, the proposed model surpasses the baseline model, TRL-DAG, with 36.46\%, 51.33\%, and 56.36\% lower MAE, RMSE, and MAPE values on PeMS-BAY. The proposed model obtains better results by employing a subgraph representation to eliminate redundant information for spatial details and utilising the Mamba model to effectively capture long-term temporal information. 

Furthermore, Table \ref{Table:2} presents a comparative analysis between the baseline models and the proposed model on both the SZ-Taxi and LOS-loop datasets. The baseline model, UAT-GCN, outperforms other baseline models. On the other hand, the proposed model outperforms the UAT-GCN with 10.77\%, 2.95\%, and 1.86\% lower MAE, RMSE, and MAPE values on the SZ-Taxi dataset. Similarly, the proposed model obtains 20.97\%, 28.92\%, and 40.44\% lower MAE, RMSE, and MAPE values than UAT-GCN on the PeMS-BAY dataset. The proposed model leverages subgraph representation and the Mamba model to accurately capture spatial-temporal details. It reveals that the proposed model has a significant impact on real-time traffic speed forecasting.
\subsection{Traffic Flow Visualization}
\begin{figure}[H]
\centering
\resizebox{0.7\textwidth}{!}{
\begin{subfigure}[t]{0.5\textwidth}
\includegraphics[width=\textwidth]{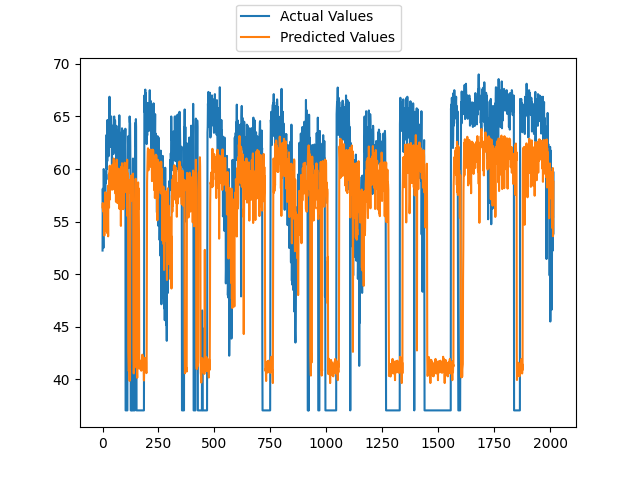}
  \caption{Traffic flow on METR-LA}
  \label{fig: METR-LA}
\end{subfigure}
   \hspace{0.011\textwidth}
\begin{subfigure}[t]{0.5\textwidth}
  \includegraphics[width=\textwidth]{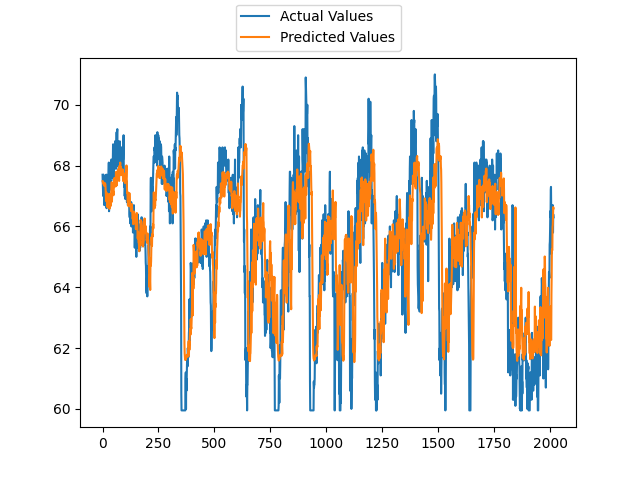}
  \caption{Traffic flow on PeMS-BAY }
  \label{fig: PeMS-BAY}
\end{subfigure}
}
\caption{Traffic flow analysis on METR-LA and PeMS-BAY datasets }
\label{fig:traffic_flow_Metrla-Pemsbay}
\end{figure}

\begin{figure}[H]
\centering
\resizebox{0.7\textwidth}{!}{
\begin{subfigure}[t]{0.5\textwidth}
\includegraphics[width=\textwidth]{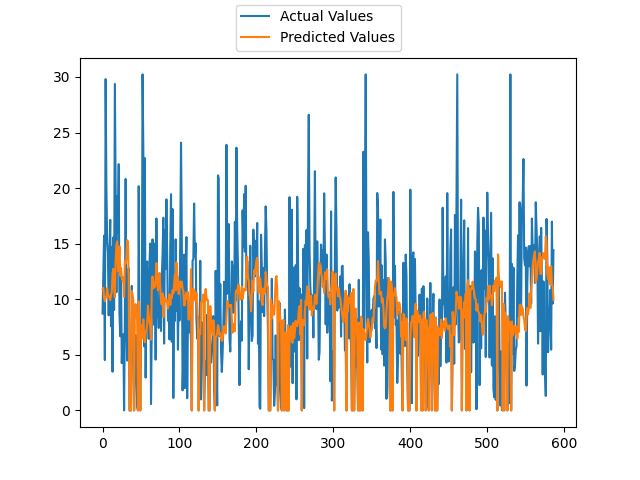}
  \caption{Traffic flow on SZ-Taxi}
  \label{fig: Weekdays}
\end{subfigure}
   \hspace{0.011\textwidth}
\begin{subfigure}[t]{0.5\textwidth}
  \includegraphics[width=\textwidth]{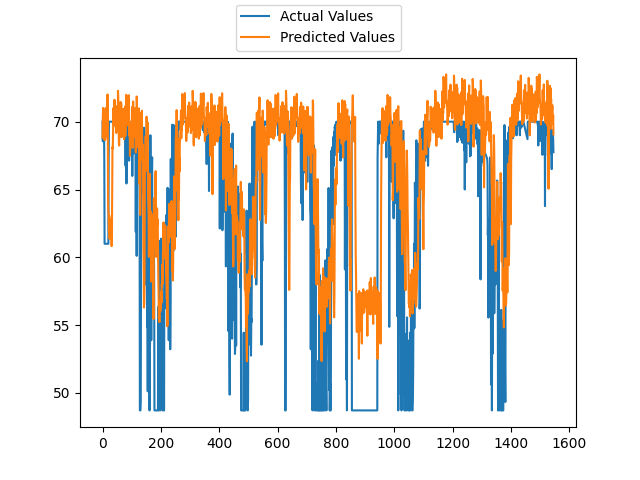}
  \caption{Traffic flow on LOS-loop }
  \label{fig: Weekend}
\end{subfigure}
}
\caption{Traffic flow analysis on SZ-Taxi and LOS-loop datasets}
\label{fig:Sz-taxi-los-loop}
\end{figure}

To examine the reliability of the proposed model, the actual traffic speed and the predicted traffic speed for a particular segment are considered across all datasets. Figure \ref{fig:traffic_flow_Metrla-Pemsbay} depicts the difference between the actual and predicted traffic speed on METR-LA and PeMS-BAY datasets. It is observed that the predicted traffic speed is very close to the actual traffic speed. Similarly, Figure \ref{fig:Sz-taxi-los-loop} illustrates that the predicted traffic speed is almost similar to the actual traffic speed. Therefore, the proposed model demonstrates sufficient reliability in predicting traffic speeds. 
\subsection{Ablation Study}
This section discusses about the effectiveness of each component of the proposed model. This experiment is conducted by sequentially removing the important components, such as GraphSAGE, Subgraph, Bi-Mamba, and External features, generating four new variants: Model A, Model B, Model C, 
\begin{table}[!ht]
\caption{Impact of different components of STGFN; w/o denotes the non-deployment of a particular component. }
\label{Table:4}
\centering
\resizebox{\textwidth}{!}{
\begin{NiceTabular}{|c|ccc|ccc|}
\hline
\multirow{2}{*}{Models}            & \multicolumn{3}{c|}{METR-LA}                                                                & \multicolumn{3}{c|}{SZ-TAXI}                                                                \\ \cline{2-7} 
                                   & \multicolumn{1}{c|}{MAE}            & \multicolumn{1}{c|}{RMSE}           & MAPE           & \multicolumn{1}{c|}{MAE}            & \multicolumn{1}{c|}{RMSE}           & MAPE           \\ \hline
Model A (w/o GraphSAGE)                & \multicolumn{1}{c|}{4.08}          & \multicolumn{1}{c|}{8.13}          &     10.91      & \multicolumn{1}{c|}{3.14}          & \multicolumn{1}{c|}{5.12}          &       18.42    \\ \hline
Model B (w/o Subgraph) & \multicolumn{1}{c|}{4.12}          & \multicolumn{1}{c|}{8.14}          &      10.84   & \multicolumn{1}{c|}{3.25}          & \multicolumn{1}{c|}{5.17}          &  18.59         \\ \hline
Model C (w/o Bi-Mamba)                      & \multicolumn{1}{c|}{3.79}          & \multicolumn{1}{c|}{7.84}          &  10.78         & \multicolumn{1}{c|}{2.97}          & \multicolumn{1}{c|}{4.72}          &     17.45     \\ \hline
Model D (w/o External features)        & \multicolumn{1}{c|}{3.57}          & \multicolumn{1}{c|}{7.21}          &   10.12        & \multicolumn{1}{c|}{2.87}          & \multicolumn{1}{c|}{4.15}          &      16.78    \\ \hline
STGFN (our model)                               & \multicolumn{1}{c|}{\textbf{3.34}} & \multicolumn{1}{c|}{\textbf{6.81}} & \textbf{9.25} & \multicolumn{1}{c|}{\textbf{2.39}} & \multicolumn{1}{c|}{\textbf{3.94}} & \textbf{15.84} \\ \hline
\end{NiceTabular}
}
\end{table}
and Model D. The proposed model obtains 6.44\%, 5.44\%, and 8.59\% lower MAE, RMSE, and MAPE values than Model A on the METR-LA dataset. Similarly, the proposed model reports 16.72\%, 5.06\%, and 5.57\% lower MAE, RMSE, and MAPE values than Model A on the SZ-Taxi dataset. Therefore, GraphSAGE has a sufficient impact on the performance improvement of the proposed model. Furthermore, the proposed model outperforms Model B, Model C, and Model D, highlighting the importance of other components, including Subgraph, Bi-Mamba, and External features. 
\subsection{Performance Analysis}

\begin{table}[!ht]
\caption{The training and inference times analysis for baseline and proposed models }
\centering
\label{Table: 4}
\begin{NiceTabular}{|c|cc|}
\hline
\multirow{2}{*}{Models} & \multicolumn{2}{c|}{METR-LA}                             \\ \cline{2-3} 
                        & \multicolumn{1}{c|}{Training (s/epochs)} & Inference (s)  \\ \hline
DCRNN                   & \multicolumn{1}{c|}{650.64}             & 110.52         \\ \hline
STGCN                   & \multicolumn{1}{c|}{251.35}             & 94.56          \\ \hline
STSGCN                  & \multicolumn{1}{c|}{306.54}             & 11.52          \\ \hline
GWN                     & \multicolumn{1}{c|}{139.46}             & 6.27           \\ \hline
TRL-DAG                 & \multicolumn{1}{c|}{210.25}             & 10.81          \\ \hline
Proposed model          & \multicolumn{1}{c|}{\textbf{23.10}}        & \textbf{0.265} \\ \hline
\end{NiceTabular}
\end{table}

\begin{table}[!ht]
\centering
\caption{The training and inference times analysis for baseline and proposed models }
\label{Table: 5}
\begin{NiceTabular}{|c|cc|}
\hline
\multirow{2}{*}{Models} & \multicolumn{2}{c|}{SZ-TAXI}                            \\ \cline{2-3} 
                        & \multicolumn{1}{c|}{Training (s/epochs)} & Inference (s) \\ \hline
TGCN                    & \multicolumn{1}{c|}{0.94}               & \textbf{0.04} \\ \hline
Graph-WaveNet           & \multicolumn{1}{c|}{4.17}               & 0.08         \\ \hline
STSGCN                  & \multicolumn{1}{c|}{2.20}               & 0.28          \\ \hline
UAT-GCN                 & \multicolumn{1}{c|}{1.13}               & 1.94          \\ \hline
Proposed model          & \multicolumn{1}{c|}{\textbf{0.63}}               & 0.065         \\ \hline
\end{NiceTabular}
\end{table}

An efficient model should meet the deployment criteria: it should be lightweight, have low training time, and low inference time. Therefore, complexity analysis of any proposed model is essential. Table \ref{Table: 4} describes the training time and inference time of the baseline models and the proposed method on the METR-LA dataset. The training time and inference time of the proposed model are significantly lower than those of other baseline models. Similarly, Table \ref{Table: 5} also illustrates that the proposed method achieves lower training time than all baseline models and lower inference time than all the mentioned models, except for TGCN. The proposed framework utilizes the subgraph representation of the whole traffic graph for spatial information, as well as a lightweight Mamba model for temporal details. The subgraph representation reduces the number of nodes by leveraging the correlation between nodes. Moreover, the Mamba model is lightweight and parallel trainable. The combined effects of subgraph representation and the Mamba model result in significantly lower training and inference times. Therefore, the proposed model demonstrates computational efficiency and performance stability in real-time. 

\section{Conclusion}
\label{conclu}
In this paper, a graph-based framework is proposed to forecast traffic speed, aiming to maintain smooth traffic movement and reduce environmental and economic losses. The framework incorporates a subgraph representation technique, embedded GraphSAGE, and Bi-Mamba to capture the critical spatial-temporal information. The subgraph is constructed from the original traffic graph based on the correlation between the nodes to reduce the flow and processing of duplicate information. GraphSAGE captures spatial information, while Bi-Mamba is integrated to encapsulate temporal details. The external features are passed through a fully connected neural network to precisely capture the spatial-temporal patterns. Finally, all processed spatial-temporal information and external features are concatenated using an attention mechanism to predict the traffic speed. The proposed framework achieves better traffic speed results than other models on four traffic speed datasets. The ablation study and traffic visualization analysis validate the effectiveness of the components and reliability of the model. Moreover, the complexity analysis demonstrates the computational efficiency and robustness in real-time traffic speed prediction. 

The proposed framework is limited in its application, as it is trained using traffic speed data from highways. The weather factor is also not included as an external feature, as adverse weather affects the traffic flow pattern. Therefore, designing a traffic speed framework including the influential external features for hierarchical traffic speed prediction could be a future direction of this paper.

\bibliographystyle{IEEEtran}
\bibliography{ref.bib}
\end{document}